\RequirePackage[T1]{fontenc}
\PassOptionsToPackage{hyphens}{url}
\documentclass[lettersize,journal]{IEEEtran}
\usepackage{amsmath,amsfonts,amssymb,graphicx,array,cite,url}
\usepackage{multirow,booktabs}\usepackage{stfloats}
\begin{document}
\title{Watermarking Across Avatar Synthesis for\\Digital Human Authenticity in the Metaverse}
\author{Yijie Lin, Ching-Chun Chang, Jun~Liu, Weihang~Ran, Ye~Yao, and Isao~Echizen%
\thanks{This work was supported in part by JSPS KAKENHI under Grant JP21H04907 and Grant JP24H00732, in part by JST CREST under Grant JPMJCR20D3 and Grant JPMJCR2562 including AIP challenge program, in part by JST AIP Acceleration under Grant JPMJCR24U3, and in part by JST K Program under Grant JPMJKP24C2, Japan. (Corresponding author: Ching-Chun Chang.)}%
\thanks{Y. Lin is with the Department of Information Engineering and Computer Science, Feng Chia University, Taichung 407, Taiwan (email: p1263670@o365.fcu.edu.tw).}%
\thanks{C.-C. Chang, J. Liu, W. Ran, and I. Echizen are with the Information and Society Research Division, National Institute of Informatics, Tokyo 101-8430, Japan (emails: ccchang@nii.ac.jp; csjunliu@nii.ac.jp; whran@nii.ac.jp; iechizen@nii.ac.jp).}%
\thanks{Y. Yao is with the School of Cyberspace, Hangzhou Dianzi University, Hangzhou 310018, China (email: yaoye@hdu.edu.cn).}%
\thanks{I. Echizen is also with the Graduate School of Information Science and Technology, University of Tokyo, Tokyo 113-8656, Japan.}%
}
\maketitle

\begin{abstract}
Assessing the authenticity of digital human avatars in the metaverse requires traceable links to the photographs from which they are synthesized. Unlike conventional image distortions, photo-based avatar synthesis through 3D face reconstruction transforms a source photograph into facial geometry and texture, thereby requiring watermark information to survive this reconstruction process. This paper introduces a reconstruction-aware training channel for watermark transfer across avatar synthesis using a learned photograph-to-texture surrogate. The differentiable surrogate is frozen during joint encoder-decoder optimization, allowing texture-domain recovery errors to guide source-image embedding without backpropagating through or modifying the actual reconstruction model. During evaluation, watermarked images undergo actual 3D face reconstruction, and messages are recovered from the resulting facial textures. Experiments on 5,000 held-out FFHQ photographs show that payload bit accuracy after Hierarchical Representation Network (HRN) reconstruction increased from 98.53\% to 99.35\% with Bose--Chaudhuri--Hocquenghem (BCH) error correction. Mean source-image PSNR was 43.30 dB. On 500 matched photographs, joint training improved raw bit accuracy by 8.43 percentage points over decoder-only training. Further evaluations demonstrate robustness across eight attack types, achieving 95.22\% average BCH-corrected payload bit accuracy, and generalization to a second reconstruction model, 3DDFA\_V2, with 97.28\% corrected bit accuracy on CelebA-HQ.
\end{abstract}


\section{Introduction}

\IEEEPARstart{D}{igital} human avatars for the metaverse can be synthesized from a single facial photograph using monocular 3D face reconstruction \cite{ref:1,ref:2,ref:3} to estimate facial geometry and appearance. Other approaches have explored full-head reconstruction, as demonstrated by 3DCMM \cite{ref:4}, and text-guided avatar generation, as demonstrated by Text2Avatar \cite{ref:5}. These technologies also make it possible to generate avatars from publicly shared photographs without requiring the participation of the depicted individuals. A resulting avatar may preserve an individual's visual appearance without retaining a verifiable link to the source photograph or the permissions governing its use.

\begin{figure}[!b]
\centering
\includegraphics[width=\columnwidth]{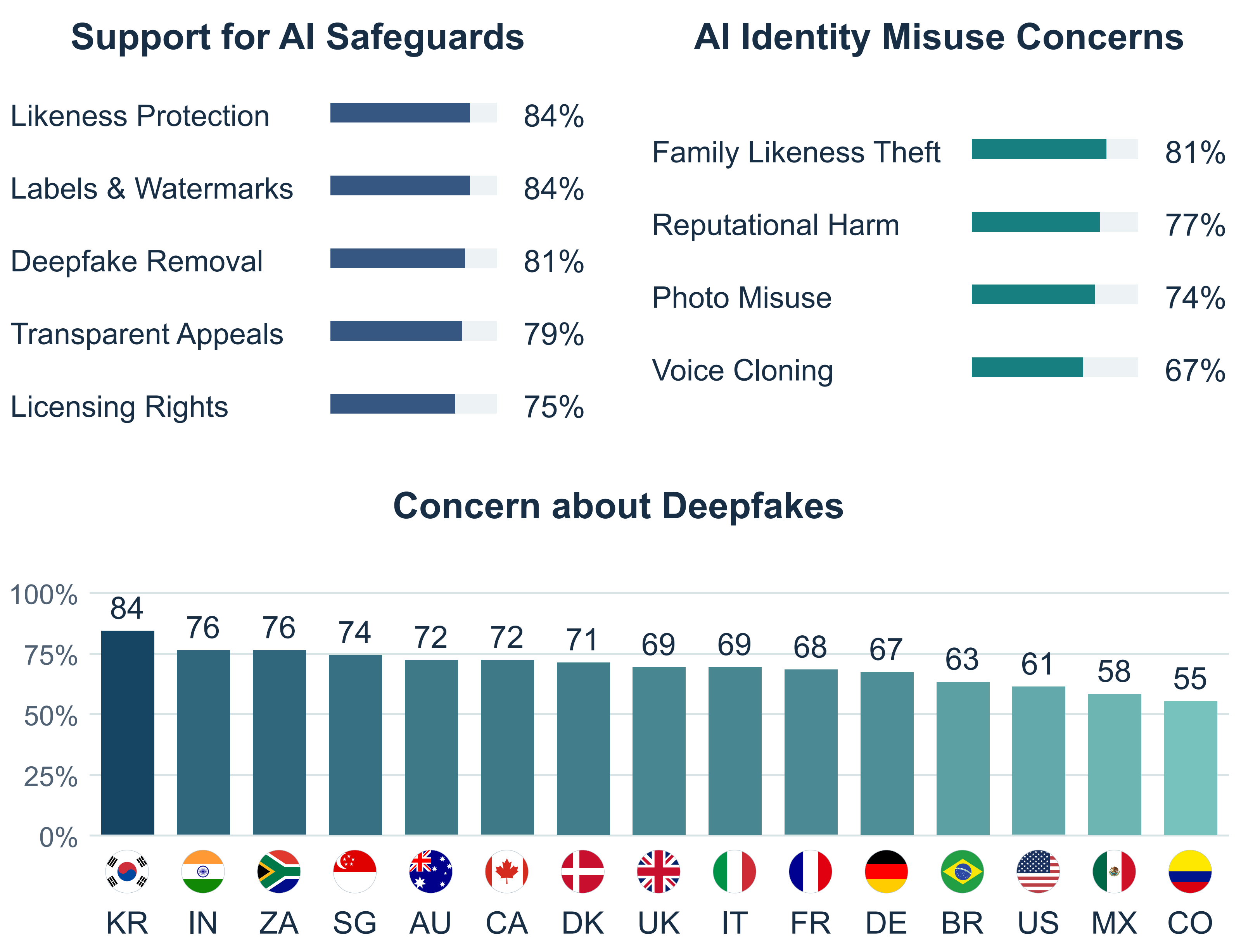}
\caption{Public Attitudes toward AI Safeguards, Identity Misuse, and Deepfakes. Top Left: Boston University and Ipsos \cite{ref:6}. Top Right: Malwarebytes \cite{ref:8}. Bottom: Microsoft \cite{ref:7}.}\label{fig:1}
\end{figure}

Public concern about the misuse of personal images and AI-generated content spans national borders. Fig.~\ref{fig:1} summarizes three surveys on digital identity and AI-generated content. In the U.S. survey, 84\% of respondents supported labeling and watermarking AI-generated content on social media \cite{ref:6}. Concern about deepfakes ranged from 55\% to 84\% across the 15 countries surveyed by Microsoft \cite{ref:7}. In a separate five-country survey, 74\% of respondents worried about misuse of their photographs \cite{ref:8}. The U.S. National Institute of Standards and Technology (NIST) describes watermarking as a way to embed provenance information in digital content \cite{ref:9}.

\begin{figure}[!t]
\centering
\includegraphics[width=\linewidth]{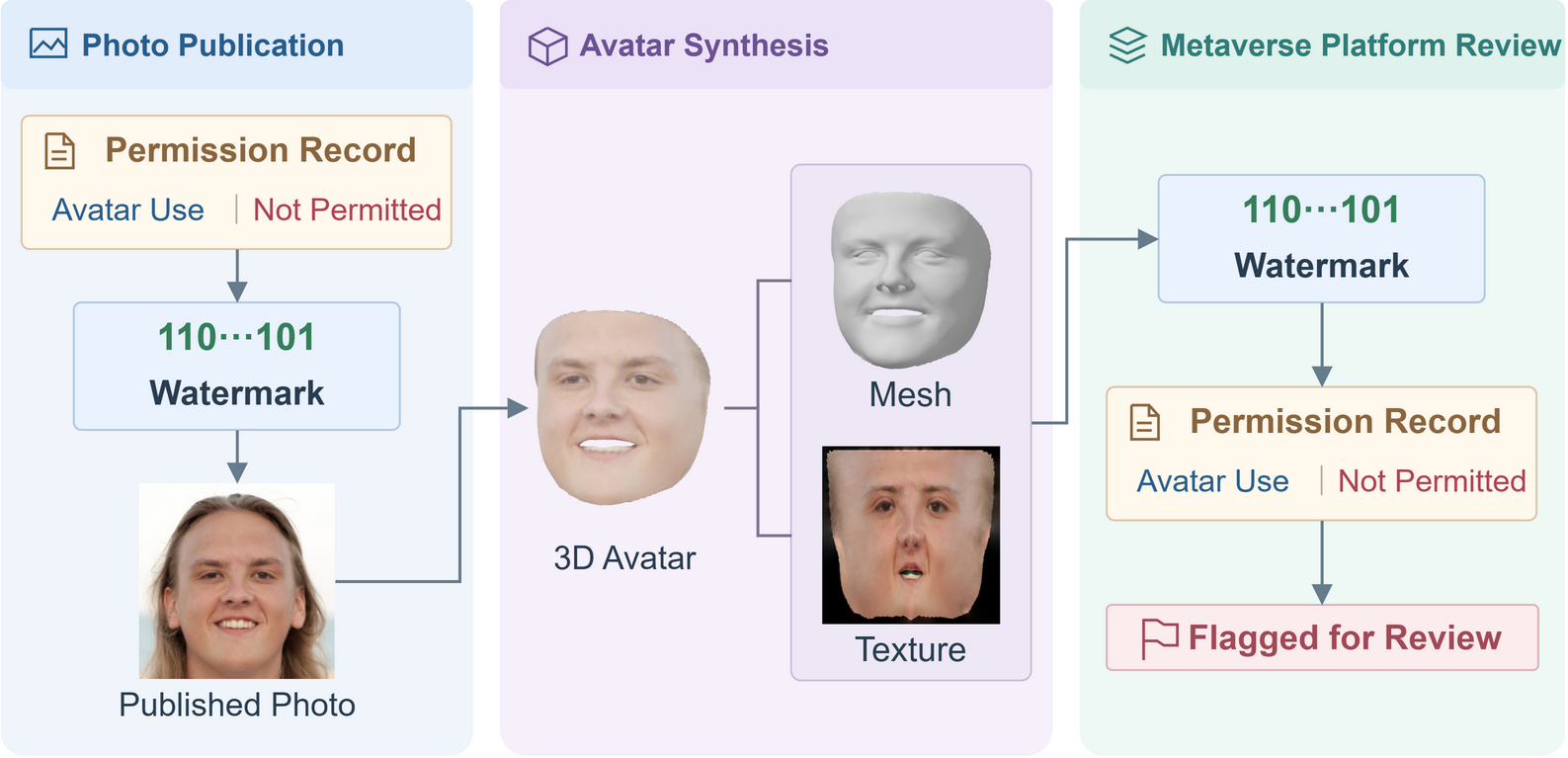}
\caption{Source and Usage-Permission Review for Photo-Derived Avatars on Metaverse Platforms.}\label{fig:2}
\end{figure}

Trust frameworks such as U-DID \cite{ref:10} address identity, provenance, and authorization in multimedia ecosystems. For photo-derived avatars, an important aspect of digital human authenticity is the ability to trace a reconstructed avatar to its source photograph and associated usage-permission records. In a 3D face model, the mesh defines the facial geometry, and the UV texture map supplies the surface color. Depending on the embedding method, the mesh or the texture can carry an identifier. We recover it from the UV texture. In the scenario illustrated in Fig.~\ref{fig:2}, a rights holder or authorized publisher embeds an identifier linked to the permission record before publishing the photograph. After avatar synthesis, the platform uses the recovered identifier to retrieve the record. If the record prohibits avatar use, the platform flags the upload for review.

\begin{figure*}[!t]
\centering
\includegraphics[width=\linewidth]{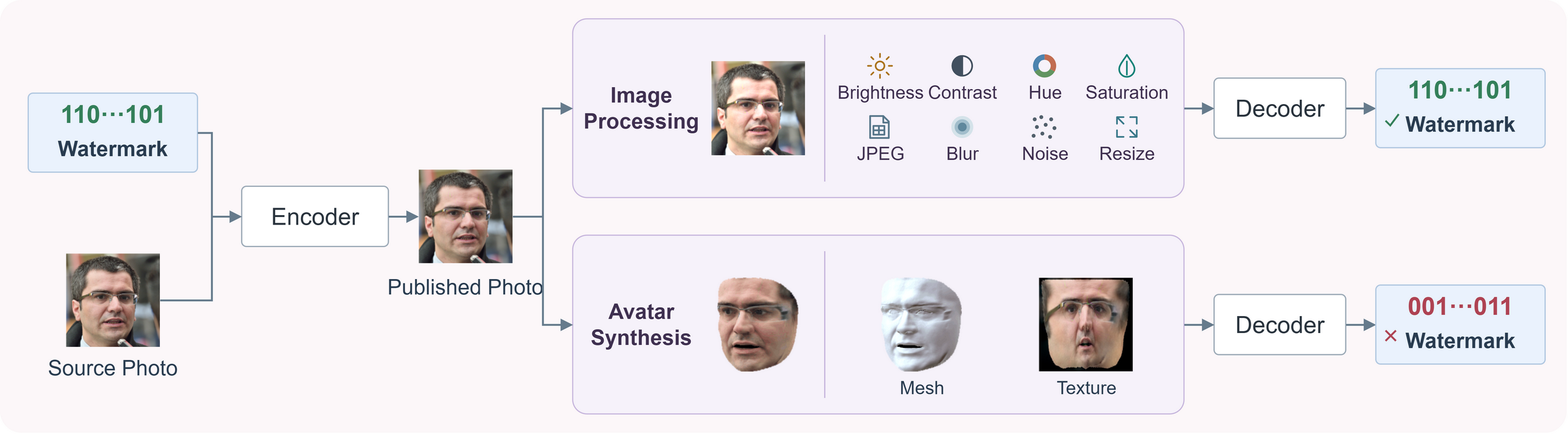}
\caption{Watermark Recovery under Conventional Image Processing and Avatar Synthesis.}\label{fig:3}
\end{figure*}

Digital watermarking embeds information in visual content for subsequent extraction. Deep image watermarking methods \cite{ref:11,ref:12} jointly optimize embedding and extraction to balance message recovery and image quality, while recent studies \cite{ref:13,ref:14,ref:15} improve robustness through feature enhancement, learned distortion simulation, and multilayer feature fusion. Fig.~\ref{fig:3} contrasts conventional image processing with 3D face reconstruction. During reconstruction, resampling facial pixels onto the UV map changes their spatial relationships and can disrupt watermark patterns that survive ordinary image processing.

Existing studies have explored watermarking in various 3D generation and reconstruction settings. MantleMark \cite{ref:16} transfers watermarks from multiple source views into radiance fields for detection in rendered images. Geometry Cloak \cite{ref:17} perturbs a source image to induce identifiable patterns in reconstructed geometry. Watermarking Avatars with Learned Textures (WALT) \cite{ref:18} uses learned texture watermarks and facial geometry to generate watermarked frames for subsequent decoding. WIS3R \cite{ref:19} and our method both start from a single marked image. WIS3R decodes a rendered view whose visible regions depend on the camera position. Our decoder directly reads the exported UV texture, where facial appearance is resampled according to the reconstructed surface geometry.
\par Preserving watermarks across photo-based avatar synthesis presents two main challenges. The first concerns appearance variations caused by 3D face reconstruction. The mesh determines where the reconstructor samples the photograph. Coordinate remapping, interpolation, and incomplete surface coverage can alter the spatial layout and appearance of the resulting texture. Consequently, the embedded watermark must remain recoverable despite these variations while maintaining visual fidelity in both the watermarked photograph and the reconstructed facial texture. The second challenge concerns gradient access during watermark training. The actual 3D face reconstruction pipeline operates as an external inference channel and is not included in watermark-training backpropagation.
\par We propose a surrogate-guided scheme for preserving watermark information across avatar synthesis. A differentiable surrogate is first trained to approximate the mapping from facial photographs to corresponding textures generated by the Hierarchical Representation Network (HRN) \cite{ref:2}. We chose HRN because it refines facial geometry and exports a UV texture that serves both as a surrogate training target and as the decoder input at test time. The pretrained surrogate is then placed between the watermark encoder and decoder and kept frozen during joint optimization. Although its parameters remain fixed, gradients can propagate through the surrogate, allowing texture-domain extraction errors to guide watermark embedding in the source photograph. During evaluation, watermarked photographs are processed by the actual HRN pipeline, and messages are extracted directly from the resulting textures. The main contributions of this work are summarized as follows:

\begin{itemize}

\item We propose a cross-representation watermarking scheme that embeds a binary identifier in a single facial photograph and recovers it from UV textures generated through 3D face reconstruction. By transferring embedded information across avatar synthesis, the proposed scheme enables source association between photo-derived avatars and their original photographs, providing a technical basis for digital human authenticity assessment.

\item We introduce a surrogate-guided learning mechanism that uses a differentiable surrogate to approximate the photograph-to-texture transformation, enabling joint optimization of the watermark encoder and decoder without backpropagating through or modifying the actual reconstruction model.

\item We demonstrate the effectiveness of reconstruction-aware training through a controlled comparison of three training strategies using the same encoder and decoder architectures. We also evaluate generalization across datasets and reconstructors, robustness to eight distortions, and the contribution of each surrogate loss term.

\end{itemize}

The remainder of this paper is organized as follows. Section II reviews related studies on image watermarking, 3D face reconstruction, and digital provenance. Section III presents the proposed scheme, including surrogate learning, watermark embedding and extraction, and the associated training objectives. Section IV evaluates visual fidelity, watermark recovery, robustness to image distortions, and generalization across datasets and reconstructors. It also presents ablation studies and comparisons with existing methods. Section V concludes the paper.

\section{Related Work}

This section reviews existing studies on deep image watermarking, monocular 3D face reconstruction, and watermarking for 3D content and digital provenance, with a focus on watermark transfer from source facial photographs to reconstructed facial textures.

\subsection{Deep Robust Image Watermarking}

Deep image watermarking jointly optimizes message embedding and extraction while maintaining visual fidelity. Hiding Data with Deep Networks (HiDDeN) \cite{ref:11} trains an encoder and decoder with noise layers that simulate image distortions. StegaStamp \cite{ref:12} incorporates transformations associated with physical imaging to support message recovery from photographed content. Mini-Batch of Real and Simulated JPEG Compression (MBRS) \cite{ref:20} incorporates both real and simulated compression into training to improve watermark recovery. Learned noise models extend transformation-aware training to distortions that are difficult to represent analytically. Fang et al. \cite{ref:21} learn an invertible noise layer to simulate black-box distortions and compensate for them before extraction. Qin et al. \cite{ref:14} simulate print-camera distortions with a deep noise network.
\par Other studies focus on watermark localization, robustness to editing, and visual fidelity. TrustMark \cite{ref:22} addresses watermarking at arbitrary image resolutions, while EditGuard \cite{ref:23} combines copyright protection with tamper localization. The Watermark Anything Model (WAM) \cite{ref:24} supports spatial localization and message recovery from watermarked regions. Robust-Wide \cite{ref:25} incorporates instruction-driven image editing into watermark learning. PixelSeal \cite{ref:26} uses adversarial training for imperceptible image and video watermarking. These studies address resolution adaptability, localization, editing robustness, and visual fidelity, whereas the present work focuses on recovering messages embedded in source photographs directly from reconstructed facial textures.
\subsection{3D Face Reconstruction and Avatar Generation}

Monocular 3D face reconstruction estimates facial geometry and appearance from a single facial photograph. Feng et al. \cite{ref:1} learn an animatable face representation with person-specific geometric detail, while Zielonka et al. \cite{ref:27} address metrically accurate facial shape estimation. Retsinas et al. \cite{ref:3} use analysis-by-neural-synthesis to improve facial expression reconstruction. These studies emphasize complementary aspects of facial shape, geometric detail, and facial expression recovery. HRN \cite{ref:2} hierarchically refines facial geometry using deformation and displacement representations and estimates facial appearance through a de-retouching module. The resulting texture map represents facial appearance using a 2D coordinate system defined by U and V. Its spatial organization differs from that of the source photograph because appearance is mapped according to the facial surface parameterization. Whereas these reconstruction methods aim to recover facial geometry and appearance, the present work treats reconstruction as a transformation channel through which messages embedded in source photographs must remain recoverable from the resulting texture.

\subsection{Watermarking for 3D Content and Digital Provenance}

Watermarking for 3D content explores different representations and recovery domains. CopyRNeRF \cite{ref:28} embeds information in neural radiance fields for recovery from rendered images, while WateRF \cite{ref:29} optimizes radiance fields to preserve recoverable messages in rendered views. GaussianMarker \cite{ref:30} studies uncertainty-aware watermark embedding in 3D Gaussian splatting, with message recovery from both Gaussian representations and rendered images. GuardSplat \cite{ref:31} embeds information in spherical harmonic features, while 3D-GSW \cite{ref:32} combines frequency-guided densification with watermark learning. NGS-Marker \cite{ref:33} targets native message recovery from local regions of the Gaussian representation.
\par For facial avatars, WALT \cite{ref:18}, introduced alongside the Robust Avatar Watermarking (RAW) benchmark, generates watermark textures in UV space and maps them onto facial frames using reconstructed geometry. Its decoder recovers messages directly from the marked frames without requiring face reconstruction during decoding. Geometry Cloak \cite{ref:17} uses source-image perturbations to induce identifiable patterns in reconstructed geometry, with the objective of disrupting unauthorized 3D reconstruction. Stable Signature \cite{ref:34} fine-tunes a latent diffusion decoder so that its outputs carry a recoverable signature, thereby associating generated content with its generating model. MantleMark \cite{ref:16} embeds view-dependent frequency patterns into multiview images and detects their presence in rendered views after radiance-field reconstruction. MarkNeRF \cite{ref:35} embeds watermarks in the images used to fit a radiance field and reads the watermark from a secret viewpoint. WIS3R \cite{ref:19} recovers a 32-bit message from a single render without access to the camera pose. Our method uses a learned surrogate during training to embed a message in a single face photograph for recovery from the reconstructed UV texture.
\begin{figure*}[!t]
\centering
\includegraphics[width=\linewidth]{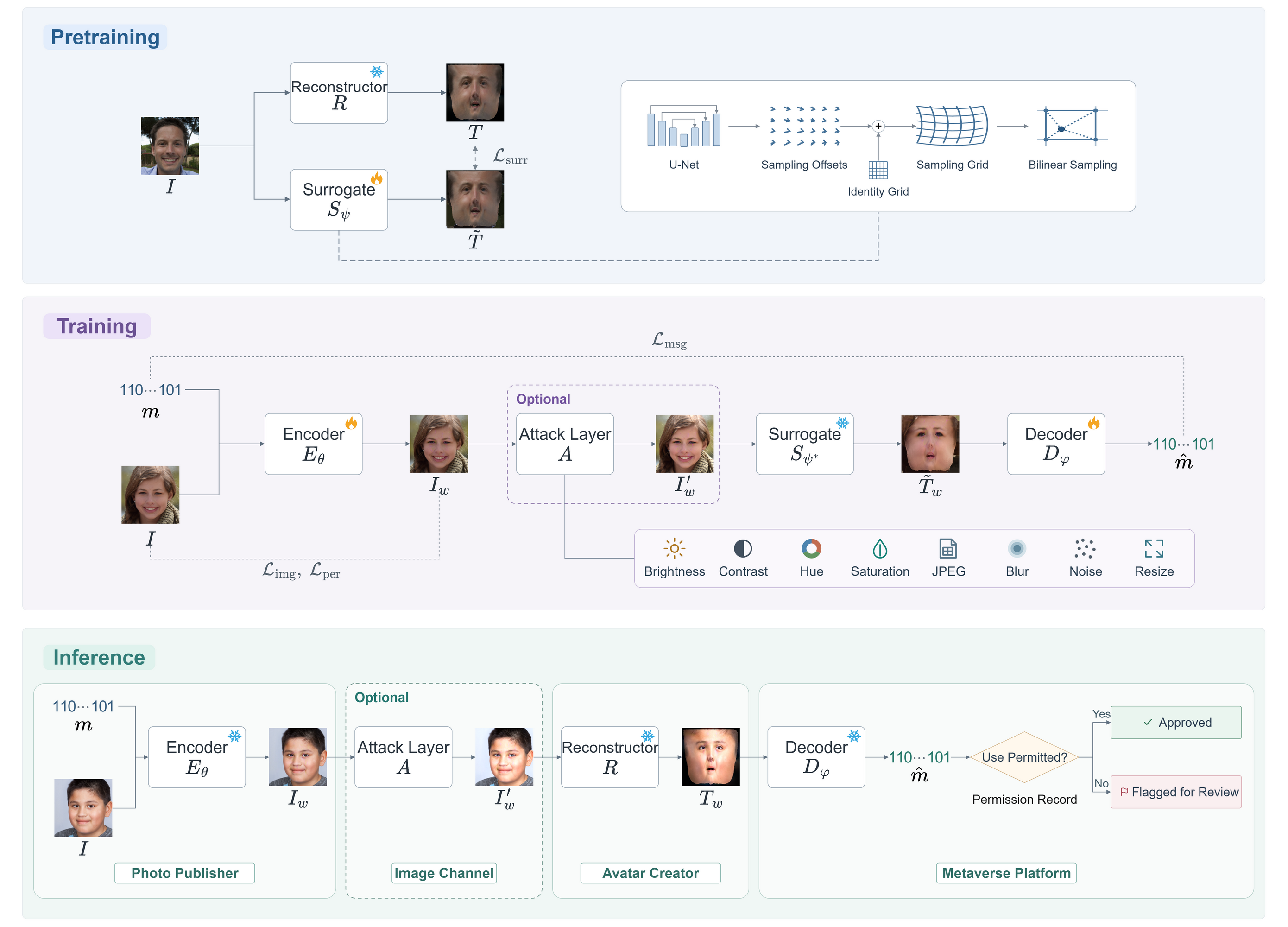}
\caption{Overview of the Proposed Scheme, including Surrogate Pretraining, Joint Watermark Training, and Inference.}\label{fig:4}
\end{figure*}

\section{Proposed Scheme}

This section presents the proposed scheme for watermark transfer through 3D face reconstruction. We formulate the source-image embedding and texture-domain recovery problem, followed by a description of surrogate learning, watermark embedding and extraction, and the associated optimization objectives. Finally, we describe message recovery from textures generated by the actual 3D face reconstruction pipeline.

\subsection{Problem Formulation and Overview}

Let \(I\) denote a source facial image and \(m \in \{ 0,1\}^{N}\) a binary embedding sequence of length \(N\). \(N\) denotes the total number of bits supplied to the encoder. An encoder \(E_{\theta}\) produces a watermarked image \(I_{w}\), and an actual face reconstruction model \(R\) maps this image to facial geometry \(M_{w}\) and a texture map \(T_{w}\). A decoder \(D_{\varphi}\) estimates the message from \(T_{w}\). Under the clean condition, the source-to-texture watermark channel is expressed as
\begin{gather}
I_{w} = E_{\theta}(I,m), \label{eq:1}\\
(M_{w},T_{w}) = R(I_{w}), \label{eq:2}\\
\widehat{m} = \mathcal{H}(D_{\varphi}(T_{w})). \label{eq:3}
\end{gather}
Here, \(\theta\) and \(\varphi\) are the encoder and decoder parameters, respectively, and \(\mathcal{H}\) converts each decoder logit to a binary decision using a zero threshold. The decoder operates on resized UV textures. The objective is to preserve the visual quality of \(I_{w}\) while allowing \(D_{\varphi}\) to recover the embedded message after reconstruction.

The proposed scheme separates reconstruction modeling from watermark learning. A surrogate \(S_{\psi}\) with parameters \(\psi\) first learns to approximate the facial texture produced by \(R\). Its pretrained parameters are then fixed while the encoder and decoder are optimized through the surrogate. Between photo publication and avatar reconstruction, the published photograph may undergo routine processing, such as platform compression, or deliberate modification by a third party. During joint training, the frozen surrogate processes \(I_w\) and its distorted version \(I_w^\prime=A(I_w)\) separately, where \(A\) denotes the attack layer. At inference, the face reconstructor \(R\) replaces the surrogate. For distorted photographs, the attack layer precedes reconstruction.

Fig.~\ref{fig:4} illustrates the three stages of the proposed scheme: surrogate pretraining, joint watermark training, and inference through the actual 3D face reconstruction pipeline. Solid arrows indicate forward data flow. Dotted lines illustrate the training objectives. The dashed boxes indicate that the attack layer and its output are optional. Flame and snowflake icons denote trainable and frozen modules, respectively. All model parameters remain fixed during inference.

\subsection{Photograph-to-Texture Surrogate}

For each source photograph \(I\) paired with its HRN texture \(T\), the surrogate predicts \(\widetilde{T} = S_{\psi}(I)\). The surrogate uses an architecture based on U-Net \cite{ref:36} with feature widths of 64, 128, 256, and 512 channels. Each level contains two \(3 \times 3\) convolutions with reflection padding, batch normalization, and rectified linear unit (ReLU) activations. Three \(2 \times 2\) max-pooling operations reduce resolution; three stride-two transposed convolutions restore it, with concatenated skip features at corresponding resolutions.

A final \(3\times3\) convolution predicts a two-channel displacement field instead of directly synthesizing texture colors. Its weights and biases are initialized to zero, and a hyperbolic tangent with scale \(a\) bounds each displacement component to \(\lbrack - a,a\rbrack\). The offsets are added to an identity grid normalized to \([-1,1]\). Differentiable bilinear sampling, as used in spatial transformer networks \cite{ref:37}, produces the predicted texture from the source image on this grid, with border padding and aligned corner coordinates. This warping model approximates appearance transfer without reconstructing facial geometry.

A mask derived from the target texture suppresses nearly black background regions. For normalized red, green, and blue (RGB) texture values, the mask is
\begin{gather}
Q_{hw} = \mathbf{1}\lbrack\sum_{c = 1}^{3}T_{chw} > \tau\rbrack, \label{eq:4}\\
{\widetilde{T}}_{Q} = Q \odot \widetilde{T}, \label{eq:5}\\
T_{Q} = Q \odot T. \label{eq:6}
\end{gather}
Here, \(\mathbf{1}\lbrack \cdot \rbrack\) denotes the indicator function, \(\tau\) is the background threshold, \(h\) and \(w\) index spatial positions, \(c\) indexes color channels, and \(\odot\) denotes elementwise multiplication with the mask shared across channels. The masked prediction and reference are denoted by \({\widetilde{T}}_{Q}\) and \(T_{Q}\).
\begin{gather}
\mathcal{L}_{1} = \frac{1}{K}\|\widetilde{T}_Q-T_Q\|_1, \label{eq:7}\\
\mathcal{L}_{2} = \frac{1}{K}\|\widetilde{T}_Q-T_Q\|_2^2, \label{eq:8}\\
\mathcal{L}_{\mathrm{LPIPS}} = \mathcal{P}(\widetilde{T}_Q,T_Q). \label{eq:9}
\end{gather}
Here, \(K=3HW\) counts all entries of a masked RGB texture of height \(H\) and width \(W\). The mean absolute error in~\eqref{eq:7} penalizes deviations linearly, while the mean squared error in~\eqref{eq:8} emphasizes larger errors. In~\eqref{eq:9}, \(\mathcal{P}\) denotes learned perceptual image patch similarity (LPIPS) \cite{ref:38}. We rescale both inputs to \([-1,1]\) and compute their perceptual distance using a Visual Geometry Group (VGG) network \cite{ref:39}. The surrogate objective combines these terms with weight \(\lambda_{\mathrm{LPIPS}}\) on the perceptual loss.
\begin{equation}\label{eq:10}
\mathcal{L}_{\mathrm{surr}} = \mathcal{L}_{1} + \mathcal{L}_{2} + \lambda_{\mathrm{LPIPS}} \mathcal{L}_{\mathrm{LPIPS}}.
\end{equation}

\subsection{Watermark Embedding and Extraction}

Let \(I_{w}' = A(I_{w})\) denote the output of the attack layer for the watermarked image in~\eqref{eq:1}. The frozen surrogate predicts a facial texture from this image, and the decoder estimates the embedded message from the predicted texture:
\begin{gather}
{\widetilde{T}}_{w} = S_{\psi^{*}}(I_{w}'), \label{eq:11}\\
z_A = D_{\varphi}(\widetilde{T}_{w}). \label{eq:12}
\end{gather}
Here, \(\widetilde{T}_w\) is the surrogate-predicted texture after the attack layer and \(z_A\) is the vector of message logits on the attack path. Gradients from the message loss pass through the frozen surrogate to the encoder.

The encoder projects the embedding sequence into a \(64 \times 32 \times 32\) feature tensor, bilinearly resizes it to the image resolution, and concatenates it with the image. Two 64-channel blocks, each containing a \(3 \times 3\) convolution, batch normalization, and ReLU, feed a \(1 \times 1\) convolution that predicts an RGB residual. An image-conditioned branch uses \(3 \times 3\) convolutions with 16 output channels and one output channel, respectively, and a sigmoid to mask the residual. The masked residual is added to the source image and clamped to [0, 1].

The decoder uses an ImageNet-pretrained 18-layer residual network (ResNet-18) \cite{ref:40}, with its initial max-pooling operation replaced by an identity mapping. Adaptive average pooling yields a 4 $\times$ 4 array of 512-channel texture features. A linear layer without dropout produces one logit for each of the 64 embedded bits. Message loss is computed from logits before thresholding.

\subsection{Joint Optimization Objective and Inference}

For each watermarked image and its embedded message, the surrogate and decoder produce two sets of logits: \(z\) for the clean input and \(z_{A}\) for the distorted input. Both predictions are evaluated against the same embedded message. The combined message loss is
\begin{equation}\label{eq:13}
\mathcal{L}_{\mathrm{msg}} = \alpha\mathcal{L}_{\mathrm{BCE}}(z,m) + (1 - \alpha)\mathcal{L}_{\mathrm{BCE}}(z_{A},m).
\end{equation}
Binary cross-entropy (BCE) is averaged over embedded bits and images in each batch. The coefficient \(\alpha\) weights the loss for clean inputs, and its complement weights the loss for distorted inputs. Image fidelity is measured between the source and watermarked images:
\begin{gather}
\mathcal{L}_{\mathrm{img}} = \frac{1}{K}\| I_{w} - I\|_{2}^{2}, \label{eq:14}\\
\mathcal{L}_{\mathrm{per}} = \mathcal{P}(I_{w},I). \label{eq:15}
\end{gather}
Here, \(K\) denotes the number of scalar entries in each RGB source image, and \(\mathcal{P}\) is the perceptual distance defined in surrogate learning. The combined objective is
\begin{equation}\label{eq:16}
\min_{\theta,\varphi}\mathbb{E}_{I,m,A}\lbrack\mathcal{L}_{\mathrm{msg}} + \lambda_{\mathrm{img}}\mathcal{L}_{\mathrm{img}} + \lambda_{\mathrm{per}}\mathcal{L}_{\mathrm{per}}\rbrack.
\end{equation}
The expectation is over photographs \(I\), messages \(m\), and transformations \(A\), including the identity. Only the encoder and decoder are updated during joint training.

At inference, the encoder embeds the message in the source photograph. The reconstructor estimates facial geometry and texture from the watermarked photograph, either directly or after the specified distortion. The decoder then recovers the message bits from the reconstructed texture by thresholding its output logits at zero.

\section{Experimental Results}

We evaluate the visual fidelity of watermarked photographs and reconstructed textures, watermark recovery after HRN reconstruction, robustness to image distortions, and generalization across datasets and reconstructors. We then examine the training strategies and surrogate loss terms through ablation studies and evaluate existing watermarking systems on reconstructed textures.

\subsection{Experimental Settings}

The experiments were conducted on a workstation equipped with an NVIDIA GeForce RTX 5080 GPU. Facial photographs were obtained from the Flickr-Faces-HQ (FFHQ) \cite{ref:41} dataset, and their corresponding texture maps were generated using HRN. HRN was used with the officially released pretrained model, without modification or fine-tuning. We split FFHQ in its original order into 60,000 training, 5,000 validation, and 5,000 test photographs. Facial images and HRN-exported textures were paired by source-image identifier for surrogate learning, while facial images with randomly generated messages were used for watermark learning. For generalization tests, we kept the encoder and decoder fixed and used clean watermarked photographs. We selected 500 photographs from each of FFHQ and CelebA-HQ \cite{ref:42} and processed each watermarked photograph with both HRN and pretrained 3DDFA\_V2~\cite{ref:43}.

We trained each stage for 200 epochs with a batch size of eight. The surrogate model was optimized using AdamW \cite{ref:44} with a weight decay of \(10^{- 4}\) and a one-cycle learning-rate schedule \cite{ref:45} with a maximum learning rate of \(10^{- 3}\), where the initial increasing phase occupied 30\% of the schedule. Surrogate pretraining used a background threshold of \(\tau = 0.05\), a perceptual weight of~\(\lambda_{\mathrm{LPIPS}} = 0.5\), and a displacement scale of \(a = 0.5\). We selected the surrogate with the lowest validation loss in~\eqref{eq:10}. Joint watermark training used Adam \cite{ref:46} with an initial learning rate of \(10^{- 4}\) for both the encoder and decoder, followed by cosine annealing \cite{ref:47} without warm restarts to \(10^{- 6}\). The image and perceptual loss weights were set to 40 and 1.2, respectively. We set \(\alpha=0.35\) in~\eqref{eq:13}.

We trained on random messages of length \(N=64\) bits. For validation and testing, we encoded a 32-bit payload using a shortened BCH code \cite{ref:48}. The embedded sequence \(m\) comprised 32 payload bits, 27 parity bits, and five zero padding bits. The code over \(GF(2^6)\) corrects up to five errors among the 59 payload and parity bits. Raw and Corrected accuracies measure the fraction of the same 32 payload bits recovered before and after BCH decoding, respectively. When the BCH decoder reported failure, we retained the raw payload.

During joint training, we used clean images for the first five epochs and then progressively increased the distortion strength. We evaluated encoder--decoder pairs on textures predicted by the frozen surrogate during validation. Exact recovery required all 32 payload bits to be correct after BCH decoding. After the attack curriculum, we required exact payload recovery on at least 95\% of clean inputs, a mean PSNR of at least 35 dB, and a mean SSIM of at least 0.98. We retained the weights of the eligible encoder--decoder pair with the highest exact payload recovery rate averaged equally across the eight attack types.

We computed PSNR and SSIM \cite{ref:49} over the full RGB photographs and UV textures, including the background, for the same 5,000 test images.

\subsection{Visual Quality}

\begin{figure}[!t]
\centering
\includegraphics[width=\linewidth]{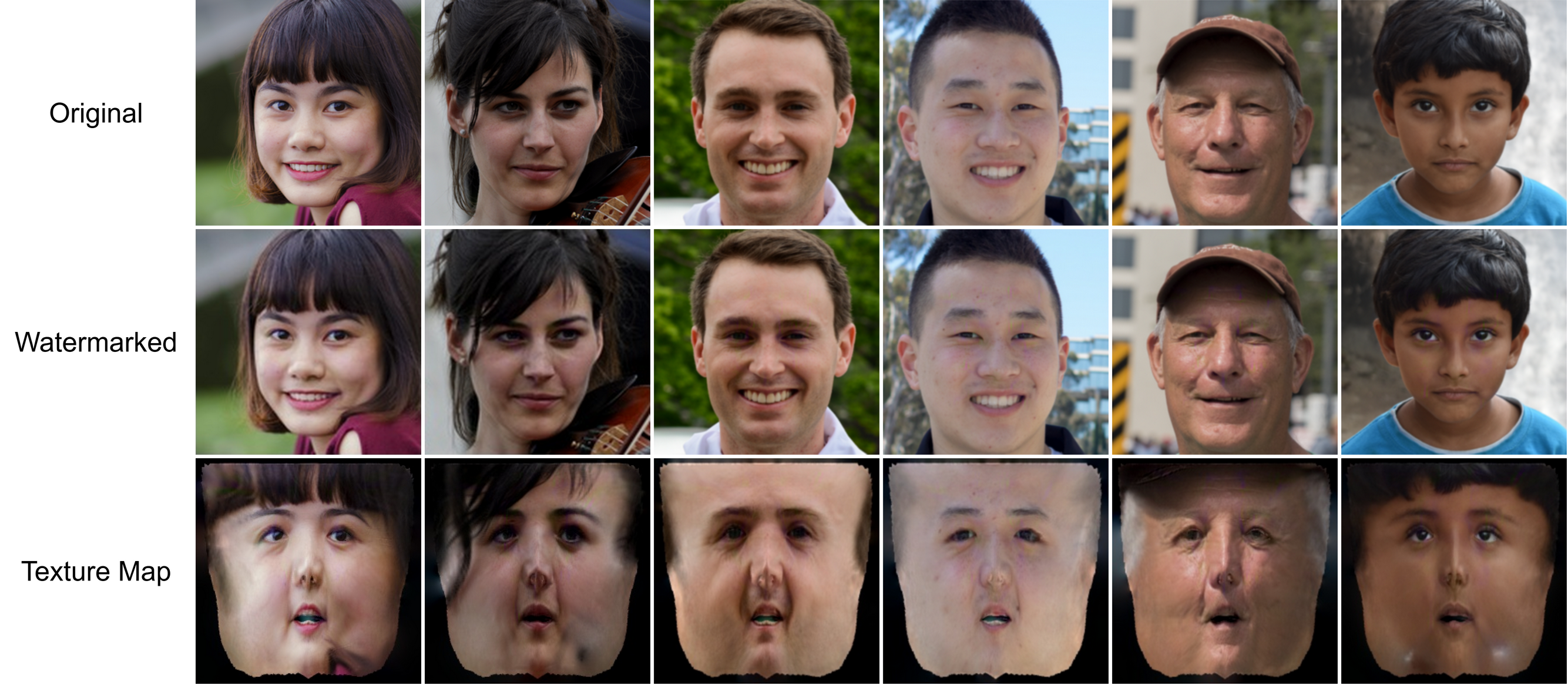}
\caption{Visual Comparison of Source Images, Watermarked Images, and Reconstructed Facial Textures.}\label{fig:5}
\end{figure}

\begin{figure}[!t]
\centering
\includegraphics[width=0.98\linewidth]{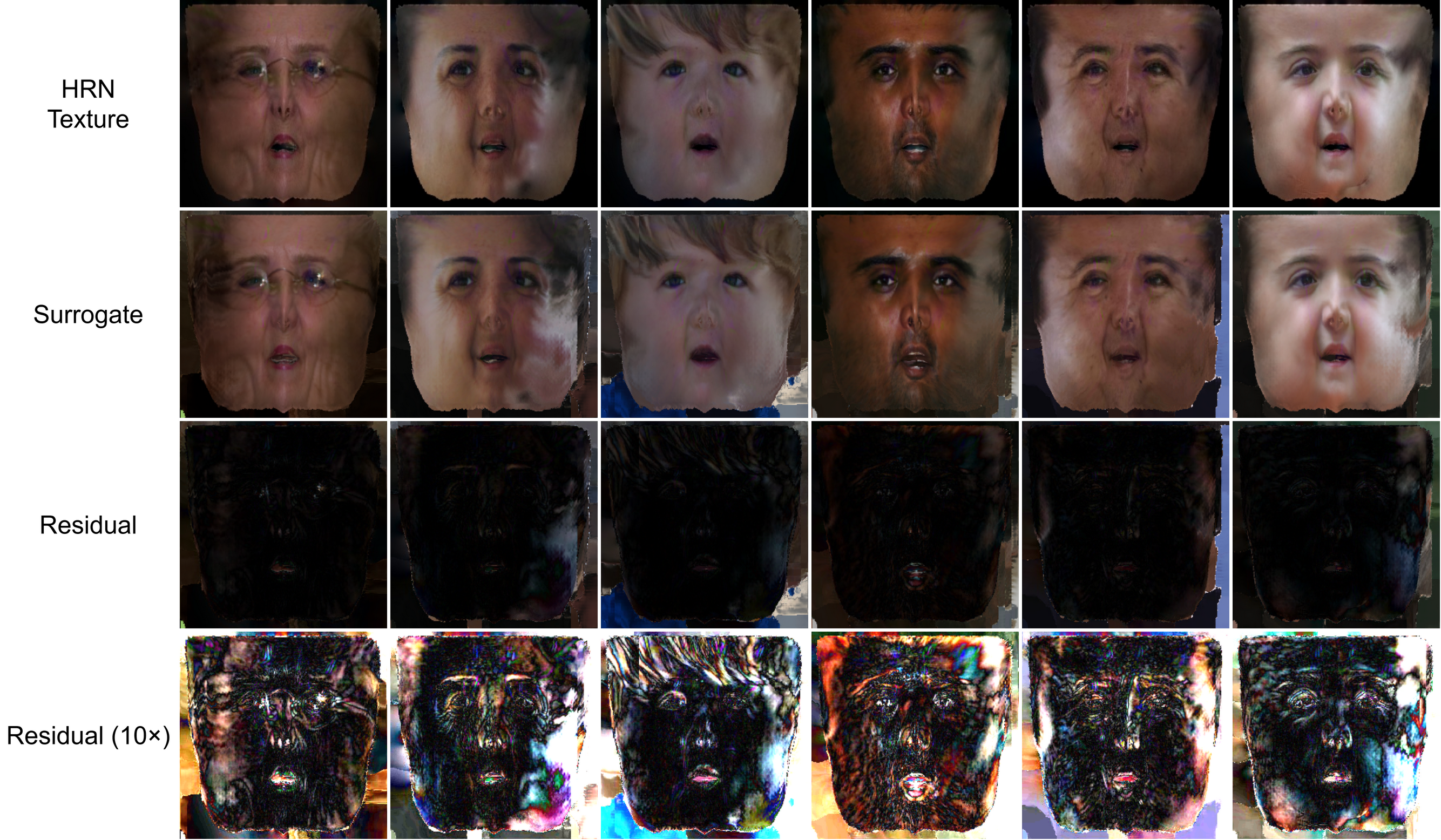}
\caption{Visual Comparison of HRN-Reconstructed and Surrogate-Predicted Facial Textures.}\label{fig:6}
\end{figure}

Fig.~\ref{fig:5} traces six photographs from watermark embedding to HRN texture reconstruction. Fig.~\ref{fig:6} compares the textures predicted by the surrogate with those reconstructed by HRN from the same watermarked inputs. Across 5,000 pairs, mean PSNR and SSIM were 19.14 dB and 0.6518.
\par
\begin{figure}[!t]
\centering
\includegraphics[width=0.98\linewidth]{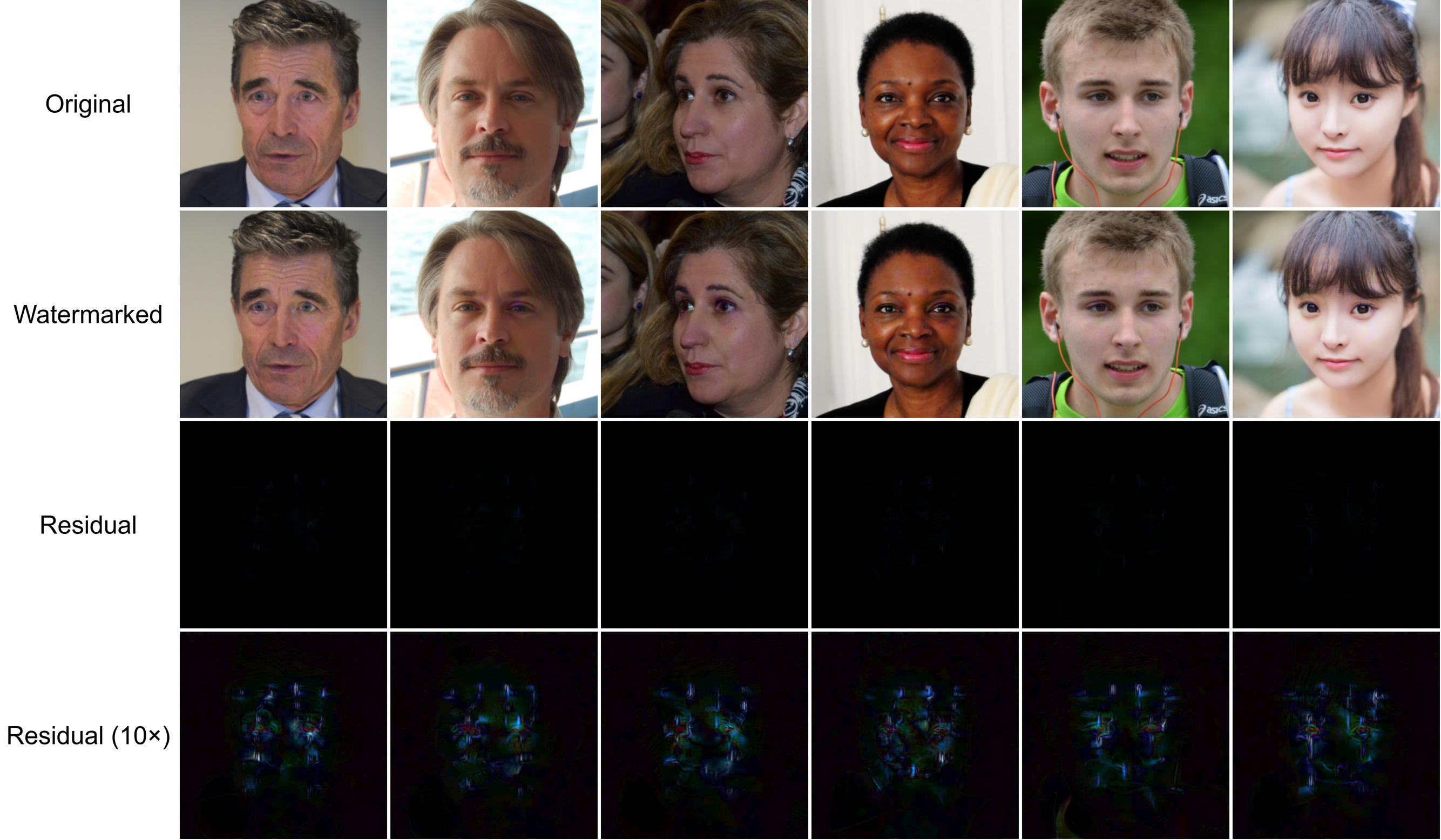}
\caption{Visual Comparison of Source and Watermarked Facial Images.}\label{fig:7}
\end{figure}

\begin{figure}[!t]
\centering
\includegraphics[width=0.98\linewidth]{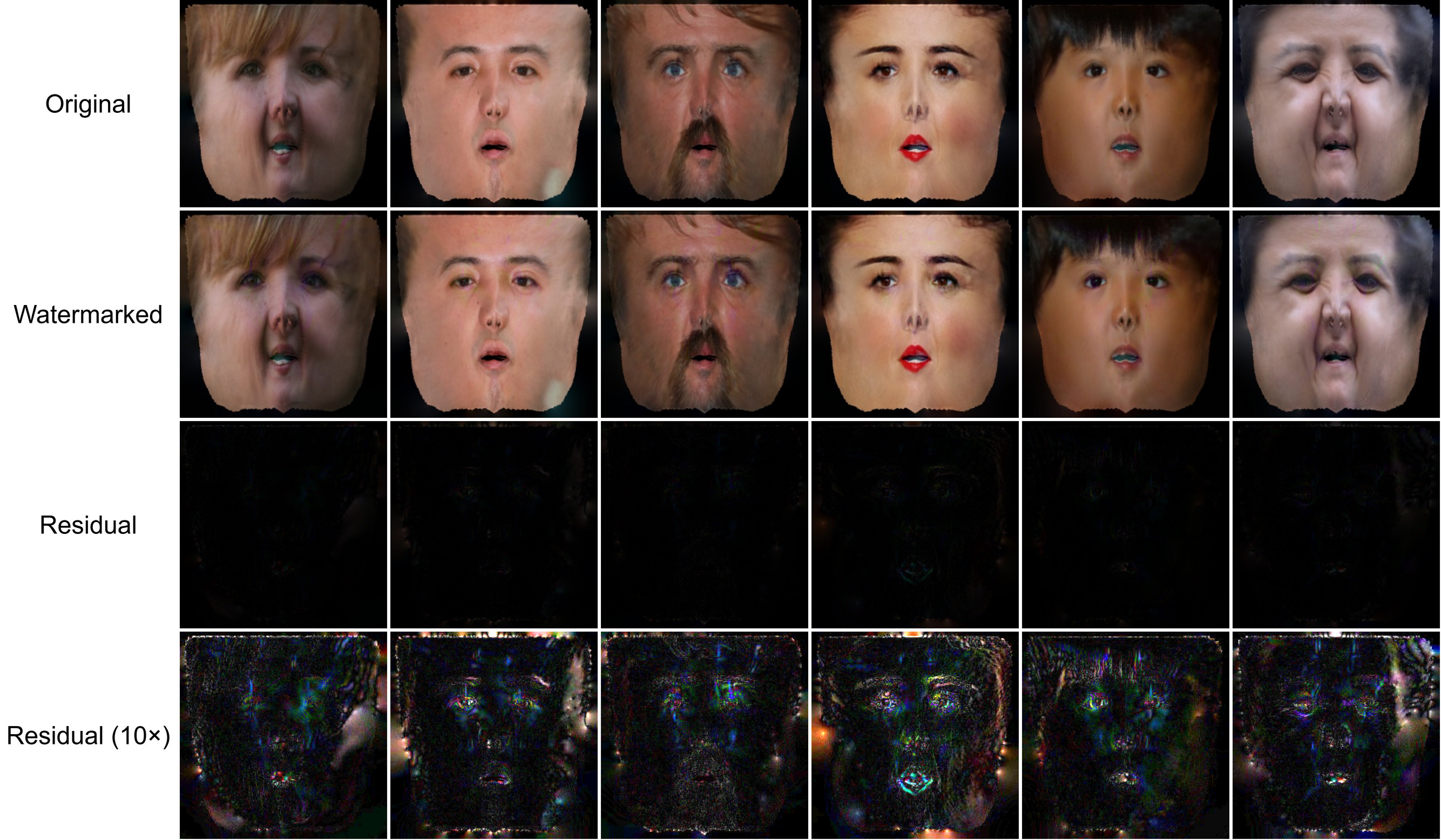}
\caption{Visual Comparison of Facial Textures Reconstructed from Source and Watermarked Images.}\label{fig:8}
\end{figure}

\begin{figure}[!t]
\centering
\includegraphics[width=\linewidth]{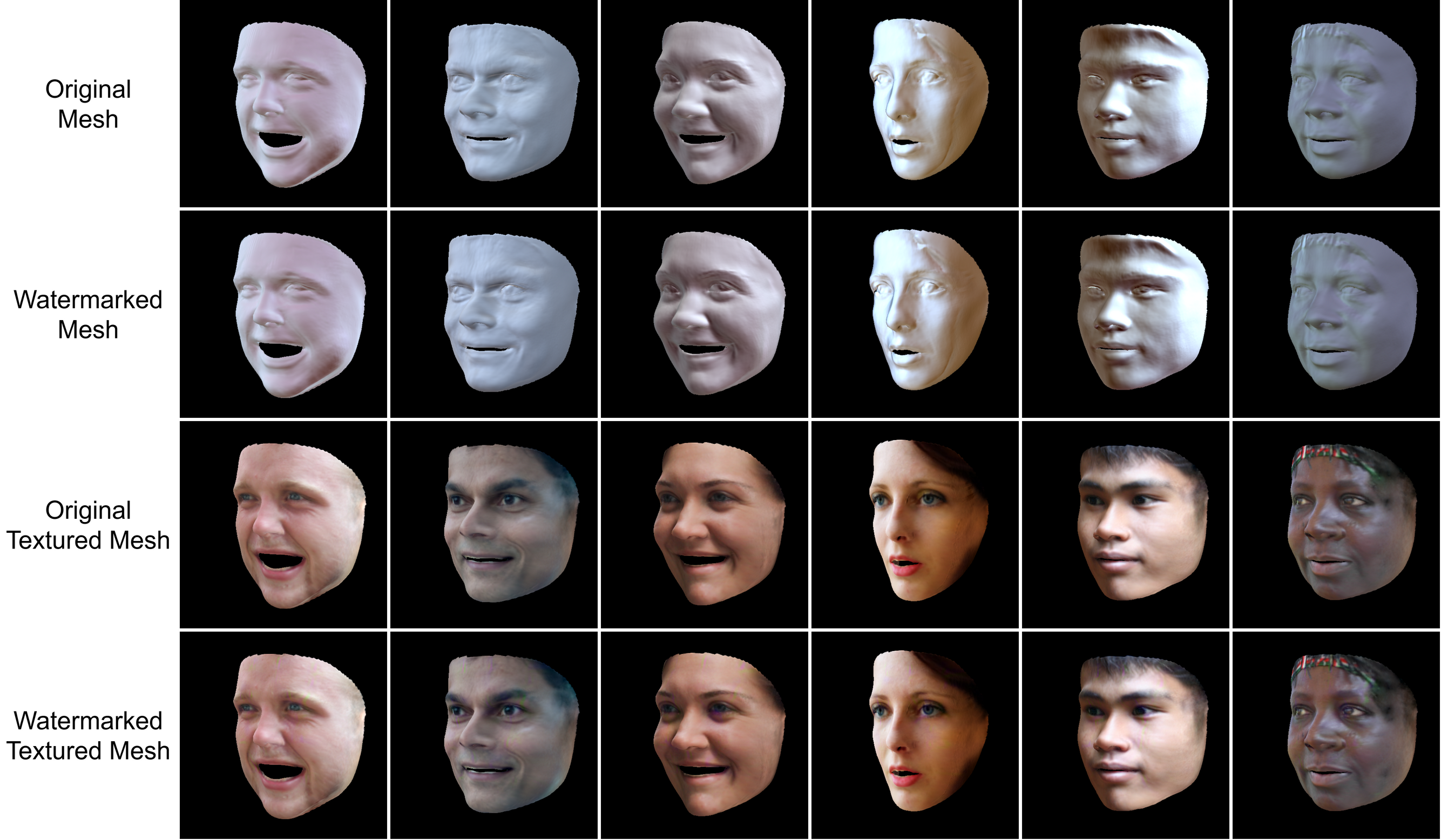}
\caption{Visual Comparison of 3D Facial Reconstructions from Source and Watermarked Images.}\label{fig:9}
\end{figure}

\begin{figure}[!t]
\centering
\includegraphics[width=\linewidth]{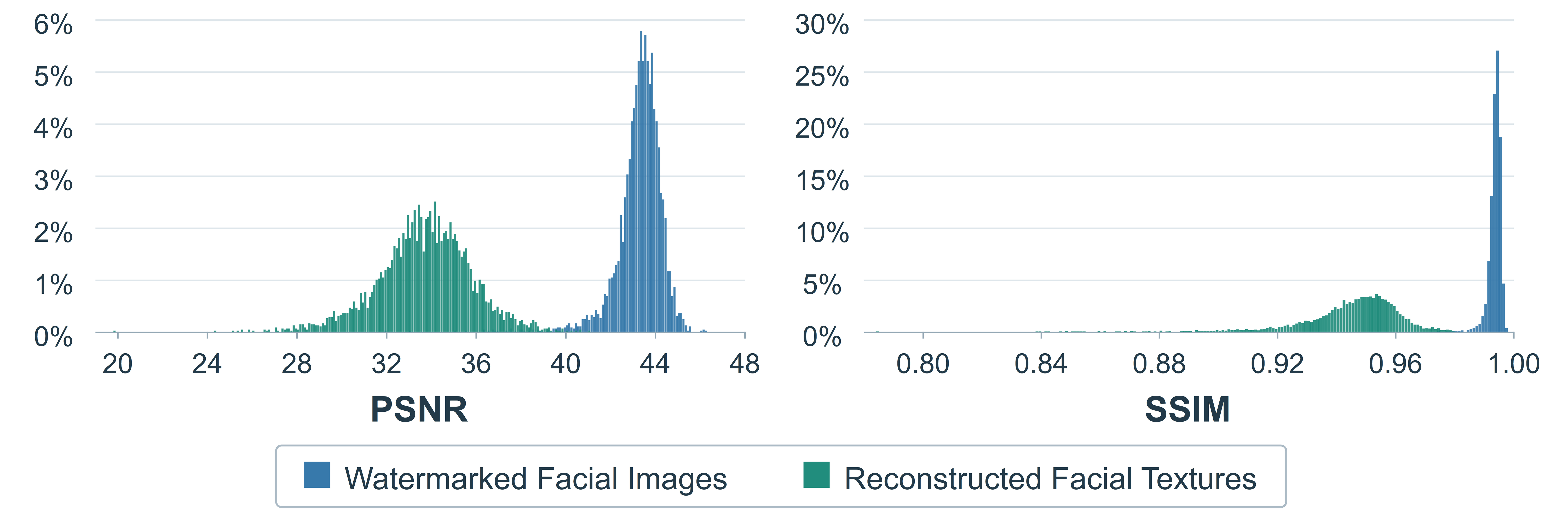}
\caption{Visual Fidelity of Watermarked Facial Images and Reconstructed Facial Textures.}\label{fig:10}
\end{figure}

 To assess the effect of embedding, we compared each photograph and its HRN texture with their watermarked counterparts. Fig.~\ref{fig:7} shows the image residuals, and Fig.~\ref{fig:8} shows the HRN texture residuals. All three residual comparisons show absolute RGB differences at their original scale and amplified tenfold. Fig.~\ref{fig:9} compares the resulting 3D reconstructions. Fig.~\ref{fig:10} compares the PSNR and SSIM distributions across 5,000 pairs. Mean PSNR and SSIM were 43.30 dB and 0.9937 for photographs and 33.70 dB and 0.9457 for HRN textures.

\begin{figure}[!t]
\centering
\includegraphics[width=\linewidth]{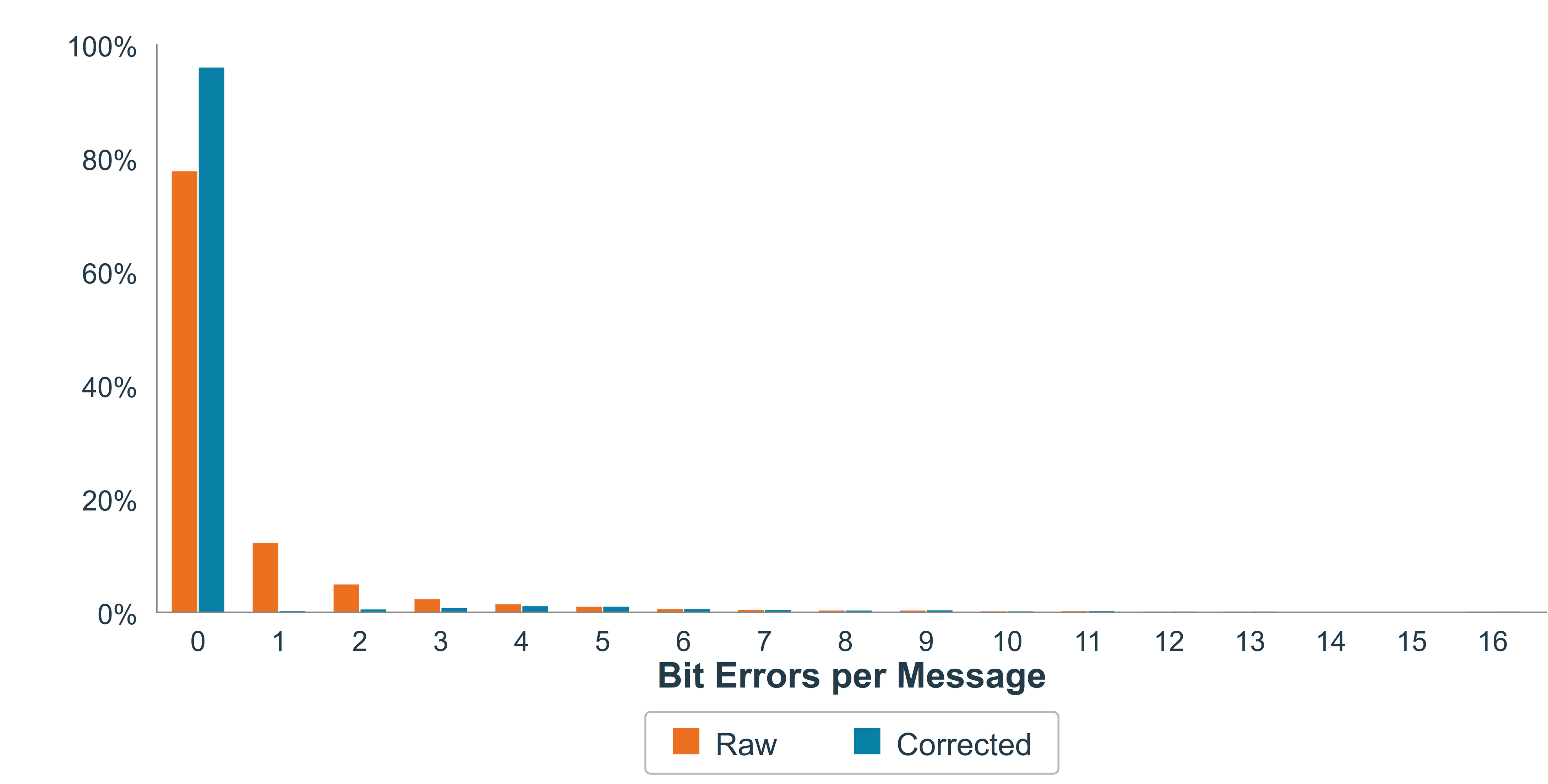}
\caption{Payload Errors before and after BCH Correction.}\label{fig:11}
\end{figure}
\begin{table}[t]
\centering
\caption{Watermark Recovery under Image Distortions before HRN Reconstruction}\label{tab:I}
\footnotesize\renewcommand{\arraystretch}{1.25}\setlength{\tabcolsep}{2pt}
\begin{tabular*}{\linewidth}{@{\extracolsep{\fill}}lcccc@{}}\toprule
Condition & Raw & Corrected & PSNR & SSIM\\\midrule
Brightness (\(\times 1.1\)) & 98.68\% & 99.45\% & 27.10 & 0.9833\\
Brightness (\(\times 1.2\)) & 98.49\% & 99.29\% & 21.29 & 0.9574\\
Brightness (\(\times 1.4\)) & 97.67\% & 98.68\% & 16.09 & 0.8832\\\addlinespace[2pt]
Contrast (\(\times 1.1\)) & 98.58\% & 99.29\% & 32.29 & 0.9545\\
Contrast (\(\times 1.2\)) & 98.59\% & 99.24\% & 27.12 & 0.9040\\
Contrast (\(\times 1.4\)) & 98.01\% & 98.93\% & 22.15 & 0.8124\\\addlinespace[2pt]
Hue (\(+ 0.025\)) & 97.94\% & 98.94\% & 34.91 & 0.9881\\
Hue (\(+ 0.05\)) & 96.32\% & 98.04\% & 29.24 & 0.9782\\
Hue (\(+ 0.1\)) & 88.55\% & 91.04\% & 23.54 & 0.9513\\\addlinespace[2pt]
Saturation (\(\times 1.125\)) & 98.76\% & 99.49\% & 36.80 & 0.9872\\
Saturation (\(\times 1.25\)) & 98.94\% & 99.47\% & 32.31 & 0.9784\\
Saturation (\(\times 1.5\)) & 99.13\% & 99.58\% & 27.03 & 0.9533\\\addlinespace[2pt]
JPEG (\(Q = 85\)) & 91.21\% & 94.11\% & 36.81 & 0.9601\\
JPEG (\(Q = 70\)) & 87.20\% & 89.26\% & 35.09 & 0.9438\\
JPEG (\(Q = 50\)) & 81.67\% & 82.00\% & 33.71 & 0.9264\\\addlinespace[2pt]
Blur (\(3 \times 3,\ \sigma = 1\)) & 96.34\% & 98.13\% & 35.37 & 0.9634\\
Blur (\(5 \times 5,\ \sigma = 2\)) & 88.13\% & 90.02\% & 30.96 & 0.9051\\
Blur (\(7 \times 7,\ \sigma = 3\)) & 77.70\% & 77.79\% & 28.55 & 0.8468\\\addlinespace[2pt]
Noise (\(\sigma = 2.5/255\)) & 98.24\% & 99.04\% & 38.12 & 0.9536\\
Noise (\(\sigma = 5/255\)) & 97.76\% & 98.88\% & 33.62 & 0.8615\\
Noise (\(\sigma = 15/255\)) & 84.03\% & 85.36\% & 24.79 & 0.5110\\\addlinespace[2pt]
Resize (\(\times 0.875\)) & 97.18\% & 98.43\% & 36.70 & 0.9732\\
Resize (\(\times 0.75\)) & 96.10\% & 97.76\% & 35.41 & 0.9640\\
Resize (\(\times 0.5\)) & 90.63\% & 92.96\% & 31.88 & 0.9227\\
\bottomrule\end{tabular*}
\end{table}

\begin{table}[t]
\centering
\caption{Generalization across Datasets and Reconstructors}\label{tab:II}
\footnotesize\renewcommand{\arraystretch}{1.24}\setlength{\tabcolsep}{1pt}
\begin{tabular*}{\linewidth}{@{\extracolsep{\fill}}clcc@{}}\toprule
Reconstructor & Accuracy & \raisebox{-1.38ex}{\shortstack{FFHQ\\(Train)}} & \raisebox{-1.38ex}{\shortstack{CelebA-HQ\\(Transfer)}}\\\midrule
HRN & Raw & $(98.44\pm4.41)\%$ & $(98.65\pm3.01)\%$\\
(Train) & Corrected & $(99.06\pm4.35)\%$ & $(99.67\pm2.20)\%$\\\midrule[0.3pt]
3DDFA\_V2 & Raw & $(96.68\pm4.43)\%$ & $(94.50\pm5.19)\%$\\
(Transfer) & Corrected & $(98.73\pm4.34)\%$ & $(97.28\pm5.90)\%$\\
\bottomrule\end{tabular*}
\end{table}

\newpage
\subsection{Watermark Recovery}

On 5,000 held-out FFHQ photographs, raw payload bit accuracy reached 99.98\% on surrogate-predicted textures and 98.53\% on HRN-reconstructed textures. The difference in raw bit accuracy between the surrogate and HRN was 1.45 percentage points. BCH decoding raised bit accuracy on HRN textures to 99.35\%. Fig.~\ref{fig:11} shows the distribution of payload bit errors before and after correction.

\setlength{\floatsep}{6pt plus 1pt minus 1pt}\setlength{\textfloatsep}{9pt plus 2pt minus 2pt}
\subsection{Robustness to Image Distortions}
\begingroup\baselineskip=11.5pt
We applied eight distortions at three strengths each to the first 500 watermarked photographs in the held-out FFHQ split. HRN reconstructed all 12,000 inputs. Table~\ref{tab:I} reports payload bit accuracy before and after BCH correction and image fidelity relative to the source photographs. Hue shifts are fractions of a full cycle, and noise levels are standard deviations on a unit intensity scale. BCH correction raised mean accuracy from 93.99\% to 95.22\% overall and from 96.15\% to 97.43\% at the two lower strengths. At the highest strength, corrected accuracy was lowest for blur at 77.79\%, followed by JPEG compression at 82.00\% and noise at 85.36\%.
\par\endgroup

\vspace*{-5pt}
\subsection{Generalization Across Datasets and Reconstructors}
\begingroup\baselineskip=11.5pt
We trained the surrogate on the FFHQ training set using HRN textures as targets. Without retraining, we evaluated both reconstructors on the same 500 photographs from the FFHQ test set and 500 from CelebA-HQ. Table~\ref{tab:II} reports mean bit accuracy and sample standard deviations. We used the frozen surrogate for joint watermark training and reserved 3DDFA\_V2 for transfer evaluation. With HRN, raw bit accuracy reached 98.44\% on FFHQ and 98.65\% on CelebA-HQ. With 3DDFA\_V2, these values fell by 1.76 and 4.15 percentage points, respectively. Switching from HRN to 3DDFA\_V2 reduced BCH-corrected bit accuracy by 0.33 percentage points on FFHQ and 2.39 points on CelebA-HQ. The larger gap on CelebA-HQ suggests that changing both the dataset and the reconstructor makes watermark transfer more difficult. Corrected bit accuracy exceeded 97\% across all four dataset--reconstructor combinations.
\par\endgroup\vspace*{-5pt}
\subsection{Ablation Studies}
\begin{figure}[!ht]
\centering
\includegraphics[width=\columnwidth]{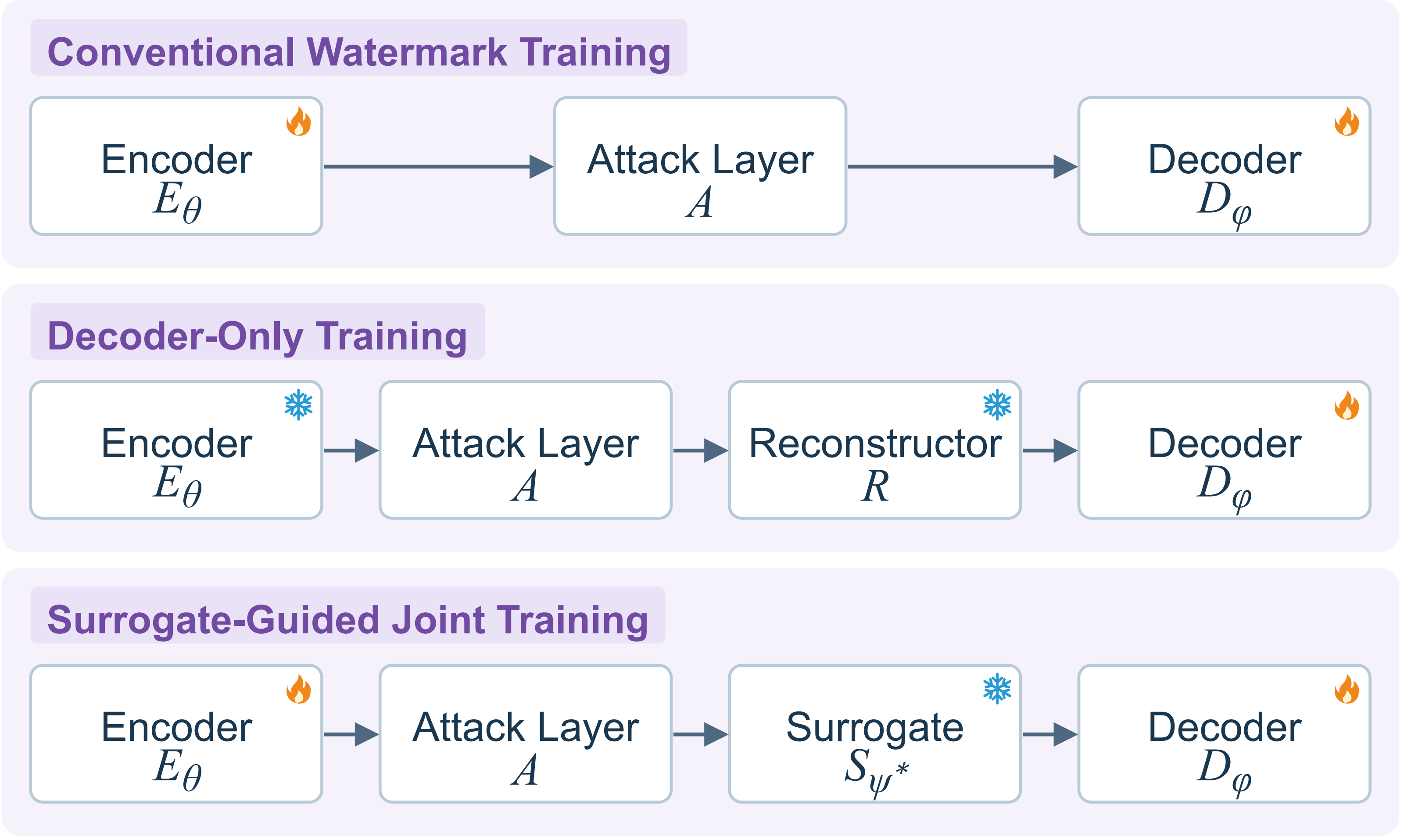}\par
\caption{Comparison of Watermark Training Strategies.}\label{fig:12}
\end{figure}

\begingroup\baselineskip=11.5pt
To assess the effect of reconstruction-aware training on watermark recovery, we compared the three strategies in Fig.~\ref{fig:12} using identical encoder and decoder architectures and the same 60,000 FFHQ training photographs. The figure shows the attack paths. Clean inputs bypass the attack layer. Conventional watermark training jointly optimizes the encoder and decoder on photographs without 3D reconstruction. Decoder-only training freezes the encoder learned through conventional watermark training and fine-tunes the decoder on UV textures exported by HRN. Our surrogate-guided joint training propagates decoding errors through a frozen differentiable surrogate to optimize both networks for recovery after reconstruction.
\par\endgroup\setlength{\intextsep}{5pt plus 1pt minus 1pt}\setlength{\textfloatsep}{10pt plus 2pt minus 2pt}

\begin{table}[!ht]
\centering
\caption{Watermark Recovery by Training Strategy}\label{tab:III}
\footnotesize\renewcommand{\arraystretch}{1.30}\setlength{\tabcolsep}{2pt}
\begin{tabular*}{\linewidth}{@{\extracolsep{\fill}}lcccc@{}}\toprule
Strategy & PSNR & SSIM & Raw & Corrected\\\midrule
Conventional Watermark Training & 44.33 & 0.9908 & 50.24\% & 50.24\%\\
Decoder-Only Training & 44.33 & 0.9908 & 90.02\% & 92.66\%\\
Surrogate-Guided Joint Training & 43.35 & 0.9936 & 98.44\% & 99.06\%\\
\bottomrule\end{tabular*}
\end{table}

\begin{table}[!ht]
\centering
\caption{Effect of Surrogate Loss Terms}\label{tab:IV}
\footnotesize\renewcommand{\arraystretch}{1.30}\setlength{\tabcolsep}{2pt}
\setlength{\tabcolsep}{0pt}\begin{tabular}{@{\hspace{9pt}}>{\raggedright\arraybackslash}m{\dimexpr.34\linewidth-9pt\relax}*{3}{>{\centering\arraybackslash}m{.22\linewidth}}}\toprule
Loss & PSNR & SSIM & LPIPS\\\midrule
Full (\(\mathcal{L}_{\mathrm{surr}}\)) & 17.76 & 0.6121 & 0.3183\\
w/o \(\mathcal{L}_{1}\) & 16.96 & 0.5953 & 0.3260\\
w/o \(\mathcal{L}_{2}\) & 17.46 & 0.6095 & 0.3194\\
w/o \(\mathcal{L}_{\mathrm{LPIPS}}\) & 18.38 & 0.6118 & 0.3980\\
\bottomrule\end{tabular}
\end{table}

\begin{table*}[!t]
\centering
\caption{Image Watermarking Methods before and after HRN Reconstruction}\label{tab:V}
\footnotesize\renewcommand{\arraystretch}{1.25}\setlength{\tabcolsep}{1.5pt}
\begin{tabular*}{\linewidth}{@{\extracolsep{\fill}}lllcc@{}}\toprule
Method & Target Challenge & Main Approach & Before HRN & After HRN\\\midrule
HiDDeN \cite{ref:11} & Image Distortions & Noise Layers & (92.99 $\pm$ 4.21)\% & (51.45 $\pm$ 8.93)\%\\
StegaStamp \cite{ref:12} & Print and Capture & Physical Distortion Simulation & (99.92 $\pm$ 0.40)\% & (50.73 $\pm$ 6.79)\%\\
MBRS \cite{ref:20} & JPEG Compression & Real and Simulated JPEG & (100.00 $\pm$ 0.00)\% & (49.91 $\pm$ 9.52)\%\\
PixelSeal \cite{ref:26} & Robustness and Imperceptibility & Adversarial Training & (99.99 $\pm$ 0.05)\% & (53.17 $\pm$ 6.34)\%\\
\bottomrule\end{tabular*}
\par\bigskip

\centering
\caption{Watermarking for 3D Reconstruction and Avatars}\label{tab:VI}
\footnotesize\renewcommand{\arraystretch}{1.20}\setlength{\tabcolsep}{3pt}
\begin{tabular*}{\linewidth}{@{\extracolsep{\fill}}llll@{}}\toprule
Method & Embedding Input & Target Challenge & Recovery Input\\\midrule
MarkNeRF \cite{ref:35} & Multiple Views & NeRF Reconstruction & Secret-View Render\\
MantleMark \cite{ref:16} & Multiple Views & Radiance-Field Reconstruction & Rendered Views\\
WALT \cite{ref:18} & UV Texture & Avatar Postprocessing & Avatar Frame\\
WIS3R \cite{ref:19} & Single Image & Image-to-3D Reconstruction & Single Render\\\midrule[0.3pt]
Proposed & Single Portrait & 2D-to-3D Face Reconstruction & Facial UV Texture\\
\bottomrule\end{tabular*}
\end{table*}
\begingroup\baselineskip=11.5pt
Table~\ref{tab:III} reports watermark recovery from HRN textures for 500 FFHQ test photographs without added distortion. Conventional watermark training and decoder-only training shared the same marked photographs and HRN textures. PSNR and SSIM measure fidelity before reconstruction. With conventional watermark training, raw bit accuracy fell from 100\% on the marked photographs to 50.24\% after HRN reconstruction, essentially the chance level for binary decisions. Fine-tuning the decoder on HRN textures raised accuracy to 90.02\%. Surrogate-guided joint training reached 98.44\%, an improvement of 8.43 percentage points over decoder-only training. PSNR decreased by 0.98 dB and SSIM increased by 0.0028. These results suggest that propagating texture-domain errors through the frozen surrogate helps the encoder learn perturbations that survive reconstruction.
\par\endgroup
To assess each surrogate loss term, we omitted the terms in~\eqref{eq:7}--\eqref{eq:9} one at a time from~\eqref{eq:10}. We trained all four models for 40 epochs from the same initialization with 10,000 training and 1,000 validation images. Table~\ref{tab:IV} reports PSNR, SSIM, and LPIPS computed over the full predicted and reference HRN texture maps for 500 held-out unmarked photographs. Omitting \(\mathcal{L}_1\) or \(\mathcal{L}_2\) reduced PSNR by 0.80 or 0.30 dB, respectively. Including the perceptual loss reduced PSNR by 0.62 dB while slightly improving SSIM and reducing LPIPS from 0.3980 to 0.3183.

\subsection{Comparison with Existing Methods}

Table~\ref{tab:V} compares payload bit accuracy before and after HRN reconstruction for HiDDeN~\cite{ref:11}, StegaStamp~\cite{ref:12}, MBRS~\cite{ref:20}, and PixelSeal~\cite{ref:26}. We evaluated the released models on the same 500 held-out FFHQ photographs without adapting them to HRN. Each model embedded one message per photograph using a prefix of the same seeded bit sequence, truncated to its native payload length. For StegaStamp, we scored the 56 information bits before BCH correction. The table reports means and sample standard deviations. Mean bit accuracy ranged from 92.99\% to 100.00\% on the marked photographs and fell to 49.91\%--53.17\% on the corresponding HRN textures.

\par Table~\ref{tab:VI} compares the embedding and recovery domains of 3D watermarking methods. MarkNeRF~\cite{ref:35} and MantleMark~\cite{ref:16} embed watermarks in multiple views and recover them from radiance-field renderings. WALT~\cite{ref:18} embeds in UV space and decodes avatar frames. WIS3R~\cite{ref:19} decodes a rendered view of an object reconstructed from a single image. Our method embeds the message in a single portrait and reads it directly from the reconstructed facial UV texture. The surrogate predicts this texture during training so that decoding errors can guide embedding without gradients from the reconstructor.
\section{Conclusion}

This paper presented a surrogate learning scheme for watermark transfer through 3D face reconstruction. During joint training, a frozen surrogate predicts HRN textures so that decoding errors can guide watermark embedding without access to gradients from HRN. On 5,000 held-out FFHQ photographs, BCH correction increased payload bit accuracy from 98.53\% to 99.35\% after HRN reconstruction. Mean PSNR was 43.30 dB for the watermarked photographs and 33.70 dB for the corresponding reconstructed textures. On 500 matched photographs without added distortion, joint training improved raw bit accuracy by 8.43 percentage points over decoder-only training. Across eight distortion families, corrected payload bit accuracy averaged 95.22\%. On 500 CelebA-HQ photographs, the frozen decoder achieved 99.67\% corrected payload bit accuracy with HRN and 97.28\% with 3DDFA\_V2. Surrogate-guided training thus enables a watermark embedded in a single portrait to survive 3D face reconstruction, preserving a traceable link to the source photograph in the avatar's UV texture.

\end{document}